\documentclass[10pt,logo,copyright]{giga-report}
\usepackage{iftex}
\ifXeTeX\microtypesetup{tracking=false}\fi
\usepackage{parskip}
\usepackage{graphicx}
\usepackage{booktabs}
\usepackage{tabularx}
\usepackage{makecell}
\usepackage{multirow}
\usepackage{array}
\usepackage{bm}
\usepackage{enumitem}
\usepackage{float}
\usepackage[section]{placeins}
\usepackage[numbers,sort&compress]{natbib}
\setcitestyle{numbers}
\usepackage[nameinlink]{cleveref}
\crefname{equation}{Eq.}{Eqs.}
\crefname{figure}{Fig.}{Figs.}
\crefname{section}{Sec.}{Secs.}
\crefname{table}{Tab.}{Tabs.}
\newcommand{\method}{GigaBrain-R0}
\newcommand{\E}{\mathbb{E}}

\newcolumntype{Y}{>{\raggedright\arraybackslash}X}
\newcolumntype{C}{>{\centering\arraybackslash}X}

\title{GigaBrain-R0: Recursive Self-Improvement-Empowered Online RL for Precise Robotic Manipulation}

\author{
\vspace{-0.1in}
\centerline{GigaBrain Team}
\centerline{{Project: \href{https://gigaai.cc/blog/gigabrain-r0}{https://gigaai.cc/blog/gigabrain-r0}}}
\centerline{Code: \href{https://github.com/open-gigaai/giga-brain-r0}
{https://github.com/open-gigaai/giga-brain-r0}}
\textbf{GigaBrain Team (alphabetical order)}:
\normalfont
Angen Ye, Guan Huang, Hengyu Zhong, Kai Liu, Lv Feng, Pengfei Yi, Weijie Ke, Xiaofeng Wang, Xinze Chen, Yang Wang, Yifei Nie, Yun Ye, Zheng Zhu
\vspace{-1em}
}
\date{}
\renewcommand{\reportdate}{2026-12-16}
\hypersetup{pdftitle={Recursive Self-Improvement-Empowered Online RL for Precise Robotic Manipulation},pdfauthor={},pdfsubject={Technical report}}

\begin{document}
\maketitle
\begin{abstract}
Precise robotic manipulation requires adapting learned skills to the poses, contacts, and execution errors encountered in deployment. We present \method, a flexible and effective online reinforcement learning framework for precise robotic manipulation that supports both Human-in-the-Loop (HIL) and Agent-in-the-Loop (AIL), with AIL enabling Recursive Self-Improvement (RSI). For robotic RSI, we use a fixed GPT-6 Astra supervisor to assess task outcomes, reset the scene and robot arm, and handle unexpected states, enabling continuous experience collection and autonomous evolution. \method\ consists of two stages: offline preparation and online learning. During offline preparation, joint action and task-progress supervision establishes a manipulation prior, reusable task features, and progress estimates. Online learning freezes the VLA and progress branch and updates a lightweight actor--critic from new interaction. Training-time real-time chunking (RTC) conditions subsequent action generation on committed commands after online adjustment, allowing inference and execution to overlap. Experiments cover five precise manipulation tasks across multiple robot platforms, including the AgileX PiPER, AgileX PiPER-X, and Maker H01. All reported online runs reach a trailing window of 10 successful attempts, first attained between episodes 27 and 49. As a demonstration of performance, we performed at least 10 consecutive trials for each task, achieving a success rate close to 100\% across all tasks. Recorded RSI sequences further demonstrate repeated practice, scene-dependent resets, and exception handling. The results demonstrate that the proposed framework can improve precise robotic manipulation through continuous interaction under both human supervision and autonomous supervision. Training code will be released.

\end{abstract}
\abscontent

\section{Introduction}
Learning to improve behavior through real-world interaction is an important route to more reliable precise manipulation~\citep{qtopt,handeye}. Vision-language-action (VLA) models have acquired rich manipulation priors from large-scale data~\citep{rt2,openvla,pi0,ye2026vla,pi05,grootn1,gigabrain07,vima}, yet reliable execution in tasks such as insertion and assembly still requires fine-grained adaptation to object poses, contact conditions, and execution deviations~\citep{grrl,expoft,emma}. Every deployment trial contains information that can inform further policy improvement: successful trajectories demonstrate feasible behaviors, while failures and deviations expose the limits of the current policy~\citep{awac,rlpd}. How robots can autonomously use these experiences to improve their manipulation policies through continued interaction is the central question of this work.

Online reinforcement learning provides a direct path to such self-improvement~\citep{serl,hilserl,recap,ye2026halo,rltoken}. Starting from an existing manipulation policy, the robot practices in the real environment, obtains feedback from execution outcomes, and converts interaction experience into policy improvement through online updates. The updated policy then returns to interaction and generates new experience for subsequent learning, forming a recursive cycle of interaction, learning, and renewed interaction. Prior manipulation knowledge provides the starting point~\citep{robomimic}, real-world interaction reveals difficulties specific to the deployment environment, and continued policy updates allow the robot to adapt its behavior to these difficulties. Deployment thus becomes a learning process in which the robot accumulates experience and improves its manipulation capabilities.

Realizing this self-improvement process for precise manipulation on physical robots requires addressing three key challenges. First, the robot must autonomously organize repeated practice by connecting task execution, outcome assessment, state restoration, and policy updates, allowing each attempt to lead into the next round of learning~\citep{r3l,selfimprovingefm}. Second, real-world interaction is costly~\citep{droid,bridgev2,embodiedreamer,mimicdreamer}, and informative feedback in precise manipulation often arises before task completion. Using intermediate stages such as approach, alignment, and contact to provide useful learning signals directly affects how efficiently interaction experience can be used~\citep{vip,liv,tcn,tcc,r3m,feat2go}. Finally, VLA inference latency~\citep{swiftvla} and chunked action execution require online action adjustments to remain aligned with the commands actually executed, so that policy learning can be integrated into continuous operation~\citep{rtc,trainingrtc,smoothrl,realtimeexpo}. These challenges concern sustained autonomous learning, informative interaction feedback, and coordination between learning and execution, respectively.

We present \method, a unified framework for precise robotic manipulation that integrates Human-in-the-Loop (HIL) and Agent-in-the-Loop (AIL) paradigms, enabling Recursive Self-Improvement (RSI) through AIL. For the AIL paradigm designed for RSI, \method\ connects autonomous interaction with online reinforcement learning in a sustained learning loop. The robot executes tasks using its current policy; the system automatically assesses each outcome, coordinates robot and object resets, and uses the collected experience for online policy updates. The updated policy then continues practicing. By integrating trial orchestration with policy optimization, \method\ enables robots to iteratively improve their manipulation policies from their own interaction experience, reducing reliance on humans to organize individual trials throughout learning.

To obtain informative learning signals from these autonomous interactions, \method\ jointly learns action prediction and task-progress estimation during offline preparation, establishing the action prior and task representation needed for online adaptation. During online learning, we freeze the base VLA and train a lightweight actor--critic to adjust its action proposals, reusing task features from the progress branch, unlike RL Token~\citep{rltoken}. Progress estimates monitor advancement within an attempt, while outcome assessment, provided by either HIL or AIL in the online learning loop, determines when an attempt ends and the subsequent process begins. Together, they connect learning during task execution with the organization of the next round of interaction.

To integrate policy improvement with continuous operation, we incorporate training-time real-time chunking (RTC)~\citep{trainingrtc} into online interaction. While the robot executes available commands, the model generates the next action chunk, using the committed commands after online adjustment as the prefix for subsequent generation. This keeps new actions consistent with the current execution context. The same mechanism is used for online experience collection and policy execution, reducing pauses caused by inference between action chunks and supporting continued experience collection and policy updates during asynchronous execution.

Our contributions are as follows:
\begin{itemize}[leftmargin=*,itemsep=3pt,topsep=3pt]
  \item We introduce \method, a flexible and effective online reinforcement learning framework for precise robotic manipulation that supports both Human-in-the-Loop (HIL) and Agent-in-the-Loop (AIL), with AIL enabling Recursive Self-Improvement (RSI). We demonstrate the respective strengths and limitations of HIL and AIL through experiments.

  \item For RSI, we leverage the AIL paradigm to enable autonomous task execution, outcome assessment, robot and object resets, exception handling, and online policy updates, thereby supporting online reinforcement learning for RSI in precise robotic manipulation.
  \item We develop task representations through offline progress supervision jointly with action prediction. The progress branch's features support online actor--critic learning, and its predicted progress distribution enables monitoring of task advancement during precise manipulation.
  \item We enable online reinforcement learning during asynchronous execution with training-time RTC. Action generation, online adjustment, and actual execution are coordinated by conditioning subsequent chunks on committed commands after online adjustment, supporting experience collection and policy learning during continuous operation.
\end{itemize}
\section{Related Work}
\label{sec:related_work}

\subsection{Generalist Manipulation Policies and VLA Models}
RT-1 demonstrates scalable language-conditioned control from diverse real-robot data~\citep{rt1}, while Open X-Embodiment provides a shared cross-robot dataset and demonstrates positive transfer through RT-X models~\citep{openx}. Octo studies open generalist policies that can be adapted to new observation and action spaces~\citep{octo}. RT-2 transfers pretrained vision-language knowledge into robotic actions~\citep{rt2}, and OpenVLA makes large-scale VLA pretraining and adaptation openly available~\citep{openvla}. The $\pi_0$ family combines pretrained vision-language knowledge with continuous action generation and heterogeneous-data co-training~\citep{pi0,pi05}; GR00T N1 further studies a dual-system VLA trained on real, human-video, and synthetic data for humanoid manipulation~\citep{grootn1}.

Within the GigaBrain series, GigaBrain-0 uses world-model-generated data to expand VLA training~\citep{gigabrain0,gigaworld0}, while GigaBrain-0.7 integrates understanding, prediction, and action in a three-system architecture~\citep{gigabrain07}. We use GigaBrain-0.7 as the pretrained manipulation backbone and study how to improve its task-specific execution through online interaction.

\subsection{Policy Adaptation and Reward Learning}
Reinforcement learning can adapt pretrained manipulation policies to the conditions encountered during deployment~\citep{vlarl,simplevlarl,grrl,expoft}. DAgger addresses deployment-distribution shift through iterative expert labeling~\citep{dagger}; SERL and HIL-SERL develop practical real-robot RL systems, with HIL-SERL incorporating demonstrations and human corrections~\citep{serl,hilserl}. DPPO fine-tunes diffusion policies with policy gradients~\citep{dppo}, while ConRFT connects offline preparation and online VLA fine-tuning through a consistency-based objective~\citep{conrft}. RECAP combines demonstrations, autonomous experience, and expert corrections for VLA improvement~\citep{recap}, while GigaBrain-0.5M* explores VLA learning with world-model-based RL~\citep{gigabrain05}.

An alternative is to retain the base policy and learn a smaller adaptation module, following the residual-learning principle~\citep{residualrl}. Policy Decorator learns residual corrections through online interaction~\citep{policydecorator}, and RL Token exposes a compact task representation for a lightweight actor--critic that refines VLA actions~\citep{rltoken}. DSRL adapts a frozen policy through its latent-noise space~\citep{diffusionsteering}, while Probe-Learn-Distill uses residual specialists to collect recovery data for subsequent VLA distillation~\citep{probelearnDistill}. Our online adaptation builds upon lightweight actor--critic refinement by retaining the VLA prior while jointly training a task-progress head, which enhances awareness of task execution progress and reuses its features for online adaptation, while continuously updating the actor–critic with newly collected interaction experience.

The usefulness of these interactions also depends on the feedback available before task completion~\citep{roboclip,eureka,text2reward}. VIP and LIV learn visual or language-conditioned representations that support dense reward construction~\citep{vip,liv}. RoboReward studies vision-language reward models for robot outcomes, including unsuccessful and partially completed behavior~\citep{roboreward}. We use offline task-progress supervision to learn features for online adaptation and estimate task advancement, while a separate outcome assessment provides task-level reward feedback and determines completion.

\subsection{Continuous Execution of Action-Chunking Policies}
Action chunking is widely used to represent coordinated manipulation behavior~\citep{act,diffusionpolicy,gigaworldpolicy,openvlaoft}, but model latency can interrupt execution between chunks. RTC addresses this issue by overlapping inference and execution and conditioning new chunks on committed actions~\citep{rtc}. Training-time RTC learns prefix conditioning directly during training~\citep{trainingrtc}. SmoothRL further aligns online policy optimization with the portion of each chunk that is actually executed under asynchronous inference~\citep{smoothrl}. We adopt training-time RTC and use the committed commands after actor adjustment as the next action prefix. This connects online action refinement to the execution context used by subsequent VLA predictions.

\subsection{Autonomous Robotic Self-Improvement}
Autonomous robot learning requires mechanisms for producing further experience as well as improving a policy~\citep{leavenotrace,autort}. R3L combines visual learning, learned rewards, and a perturbation policy to support continued real-world learning without manually resetting each trial~\citep{r3l}. RoboCat uses data generated by trained policies in subsequent training iterations, demonstrating a route to improving a generalist manipulation agent with its own experience~\citep{robocat}. More recently, Self-Improving Embodied Foundation Models jointly train behavioral cloning and steps-to-go prediction, then use the latter for reward shaping and success detection during autonomous practice~\citep{selfimprovingefm}. These studies establish a close connection between feedback, continued data collection, and policy improvement.

Language-model task management provides a complementary mechanism for organizing behavior~\citep{palme,codeaspolicies,voxposer,rth}: SayCan grounds high-level skill selection in learned affordances~\citep{saycan}, and Inner Monologue uses success feedback and scene descriptions to revise robot plans~\citep{innermonologue}. These approaches motivate separating task-level decisions from low-level execution; our supervisor applies this separation to outcome assessment, reset selection, and recovery during online practice.

\method\ brings this principle to precise manipulation by combining online actor--critic learning with a multimodal task manager. The manager assesses outcomes, selects available reset routines, and responds to unexpected scene states so that practice can continue. In this report, RSI denotes the repeated cycle in which an updated policy generates new experience for further learning. The base VLA and task-management model remain fixed during online adaptation; policy improvement occurs through the actor--critic.

\section{Method}
\label{sec:method}

\subsection{Overall Framework}
\label{sec:framework}
\method\ couples a VLA-based manipulation policy with online reinforcement learning and autonomous trial management. Given an instruction $\ell$ and an observation $o_t$ containing images and robot state, the VLA proposes an action chunk $A_t^0$ of horizon $H$. A lightweight actor uses progress-branch features to adjust the modifiable continuation of this proposal. A human or fixed GPT-6 Astra~\citep{gpt6astra} supervisor assesses outcomes and selects recovery actions, while the runtime executes commands, records experience, and coordinates learning. Within an attempt, the deployed actor generates residual corrections using a fixed parameter snapshot. Completed attempts supply trajectories for learning, and eligible updated actor snapshots are synchronized at outcome-confirmed episode boundaries for subsequent execution.

\begin{figure}[!ht]
  \centering
  \includegraphics[width=\linewidth]{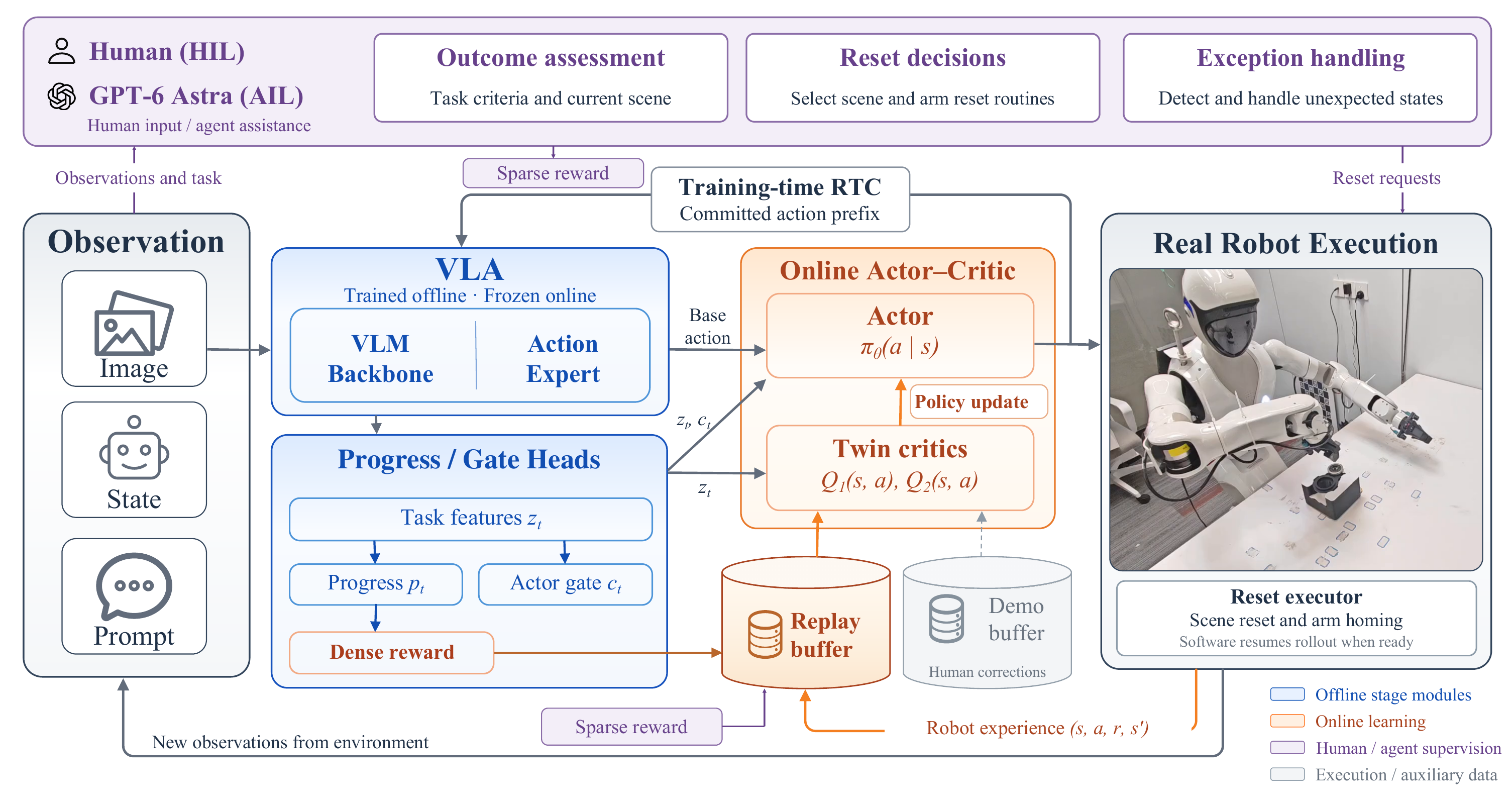}
  \caption{Architecture of \method. The VLA and progress branch are prepared offline and frozen during online adaptation. Progress features support a lightweight actor and twin critics, while progress estimates monitor task advancement. A separate frozen gate classifier selects when actor adjustments are enabled. Training-time RTC conditions subsequent action chunks on the committed commands after online adjustment. A human or fixed GPT-6 Astra supervisor assesses outcomes, requests scene and arm resets, and handles unexpected states through the available control interfaces. Software executes the requested routines and manages replay, policy updates, and rollout scheduling.}
  \label{fig:overview}
\end{figure}

As shown in \cref{fig:overview}, the system has two learning stages. Offline preparation jointly trains action prediction and task-progress estimation from successful demonstrations. Online adaptation keeps the VLA and progress branch fixed and updates the additional actor and twin critics using new interaction experience. GPT-6 Astra also remains fixed: its role is to interpret task outcomes and scene conditions, not to receive policy-gradient updates. The parameters improved by the deployment loop are those of the manipulation actor and its value estimators.

\begin{figure}[!htbp]
  \centering
  \includegraphics[width=\linewidth]{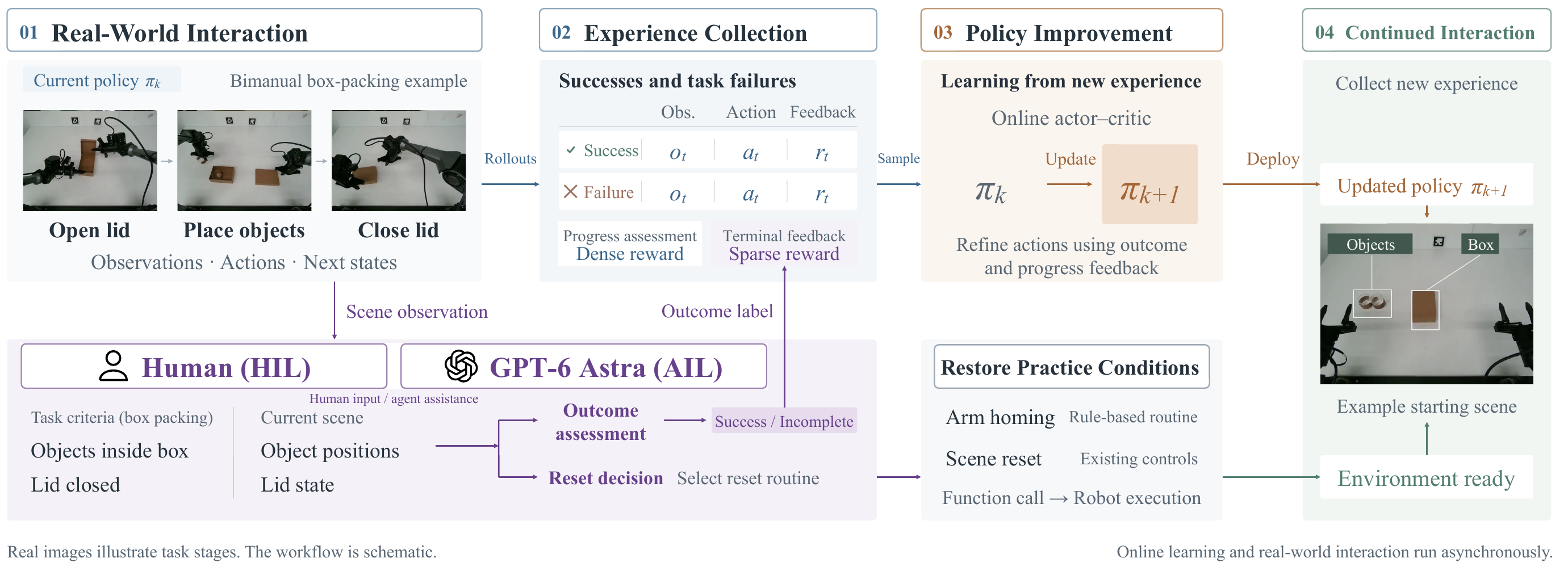}
  \caption{The workflow of \method. Interaction produces successful and unsuccessful experience for online policy improvement. Progress features support learning within an attempt, while outcome assessment and reset decisions organize subsequent attempts. Robot execution and online updates run asynchronously.}
  \label{fig:workflow}
\end{figure}

\Cref{fig:workflow} illustrates the recurring interaction process. The current policy generates trajectories, progress estimates monitor task advancement and outcome labels provide feedback, and replay supplies experience for online updates. In parallel, the supervisor coordinates restoration of the robot and scene so that the runtime can start another attempt. Updated actor parameters are returned to execution as learning proceeds. Here, recursive self-improvement refers to this repeated cycle of interaction, policy update, and renewed interaction under the improved policy; it does not require modifying the supervisor or generating new learning code.

\subsection{Autonomous Trial Management}
\label{sec:rsi}
The supervisor operates at the level of task outcomes and practice conditions. It receives task criteria and visual observations, then determines whether the attempt has achieved its objective, whether the scene needs restoration, and whether an unexpected state requires recovery. Low-level motion remains the responsibility of the manipulation policy and available robot routines. The runtime translates the supervisor's decisions into function calls and resumes rollout execution once the required restoration has completed.

\paragraph{Outcome assessment.}
The supervisor evaluates completion against task-specific criteria and supplies an outcome label $y$ for the attempt. For box packing, these criteria include placing the objects inside the box and closing the lid. Outcome feedback can also distinguish different levels of completion. For straw insertion, outcome assessment distinguishes failure, eventual completion after a failed attempt and retry, and direct completion. The runtime maps these outcome categories to task-specific numerical feedback. The categories describe the observed result and complement the task-progress features used by the learner.

\paragraph{Scene restoration and arm homing.}
Starting another attempt requires restoring both the objects and the robot to suitable states. The supervisor selects a scene-reset routine according to the observed configuration and requests arm homing when needed. For straw insertion, extracting a straw from the lid and retrieving a dropped straw require different recovery actions, even though both aim to restore the next attempt's starting scene. The selected actions are carried out through existing robot controls; arm homing itself is a rule-based routine. The decision to restore the scene is therefore separated from the mechanism that executes the motion.

\paragraph{Unexpected-state handling.}
An unsuccessful manipulation does not always leave the environment in a state covered by the nominal reset sequence~\citep{reflect}. An object may fall outside its expected placement or remain in an unsuitable configuration for another attempt. The supervisor uses the current scene to recognize such deviations and request a reset or an alternative available recovery routine. This extends trial management beyond success/failure classification: the next rollout depends on whether the practice conditions have been restored, rather than merely on whether the preceding rollout has ended.

\subsection{Offline Preparation}
\label{sec:offline}

We fine-tune GigaBrain-0.7~\citep{gigabrain07} on successful task demonstrations, jointly training action prediction and a progress head. Action supervision establishes the manipulation prior, while progress supervision prepares task features for online adaptation.

The joint objective is
\begin{equation}
 \mathcal{L}_{\mathrm{offline}}
 =\mathcal{L}_{\mathrm{action}}
 +\lambda_p\mathcal{L}_{\mathrm{progress}},
 \label{eq:offline}
\end{equation}
where $\mathcal{L}_{\mathrm{action}}$ is the prefix-conditioned action loss described in \cref{sec:rtc}, $\mathcal{L}_{\mathrm{progress}}$ is the progress prediction loss, and $\lambda_p$ controls its relative weight.

Progress targets are normalized frame positions within successful demonstrations, with annotated intervention time excluded. Only valid frames labeled as successful segments contribute to progress supervision. The progress head attention-pools the VLA prefix features and predicts a distribution over 256 uniformly spaced progress bins in $[0,1]$.

Each continuous target is converted into a soft label by linearly distributing unit probability mass between the two adjacent bin positions that bracket it; all other bins receive zero probability. A target exactly at a bin position assigns all probability mass to that bin. For a minibatch containing $N$ valid supervised frames, let $y_{n,b}$ denote the target probability for frame $n$ at bin $b$, and let $q_{n,b}$ denote the corresponding softmax probability predicted by the progress head. The progress loss is the average cross-entropy:
\begin{equation}
 \mathcal{L}_{\mathrm{progress}}
 =-\frac{1}{N}\sum_{n=1}^{N}\sum_{b=1}^{256}
 y_{n,b}\log q_{n,b}.
 \label{eq:progress}
\end{equation}
The progress estimate is the probability-weighted mean of the bin positions.

After joint training, the VLA and progress head are frozen. The pooled features before the progress prediction layers are reused by the online actor and critics, while the predicted progress distribution supports execution monitoring.

We then train a separate binary gate classifier using the frozen progress features and robot state. Its labels come from manually annotated actor-activation intervals and annotations propagated to other demonstrations: frames inside an interval are positive, and those outside are negative. The gate remains frozen online and enables residual adjustment when its predicted probability exceeds the configured threshold and execution permits.
\subsection{Online Actor--Critic Adaptation}
\label{sec:online}
Online learning starts from the offline-trained VLA, with a small warm-up collection of successful and unsuccessful trajectories used to initialize replay. We reuse the pooled feature of the progress head as the task representation:
\begin{equation}
 z_t=\operatorname{Pool}_{\psi}(H_t,M_t),
\end{equation}
where $H_t$ denotes the VLA prefix features, $M_t$ masks padding positions, and $\operatorname{Pool}_{\psi}$ is the attention-pooling module learned offline through task-progress supervision. The online actor and critics both use this same $z_t$, extracted before the progress prediction layers, as their task representation. The VLA and progress head remain frozen online, while new interaction experience updates the additional actor and critics.

\paragraph{Action adjustment.}
At each inference cycle, the actor takes task features, robot state, and a base action window as input. It adds a residual in normalized action space for the selected joints over a fixed-length window immediately after the committed prefix. This window is inserted into the base plan. At the execution interface, $A_t^0$ and $\widetilde A_t$ denote the base and adjusted candidates after the same command postprocessing, and the gate $c_t$ selects between them:
\begin{equation}
 A_t^{\mathrm{exec}}=(1-c_t)A_t^0+c_t\widetilde A_t,
 \qquad c_t\in\{0,1\}.
 \label{eq:gate}
\end{equation}
Here, $c_t=0$ selects the base proposal and $c_t=1$ selects the actor-adjusted proposal. Both candidates preserve commands already committed to execution.

\paragraph{Progress and outcome feedback.}
During execution, the frozen progress branch provides task features for online adaptation and a predicted progress distribution for monitoring stages such as approach, alignment, and contact. The supervisor's outcome label supplies task-level reward feedback at the end of an attempt. Task completion follows explicit task criteria rather than a progress threshold.

Replay records transitions between inference decisions, including new command windows, pending committed commands, accumulated rewards, and successor observations. The critics take task features and robot state together with the normalized, postprocessed command window, conditioned on the pending committed commands and their validity mask. Scene restoration supplies the starting conditions for subsequent interaction, while the rollout runtime manages the transition between attempts.

\paragraph{Policy optimization.}
Let $\phi$ denote the actor parameters and $\pi_\phi$ the complete execution policy, including the frozen VLA and online adjustment. In the deployment environment $\mathcal{E}_{\mathrm{dep}}$, the actor seeks to maximize the expected discounted return:
\begin{equation}
 J(\phi)=\E_{\xi\sim(\pi_\phi,\mathcal{E}_{\mathrm{dep}})}
 \left[\sum_{t=0}^{T-1}\gamma^t r_t\right],
 \label{eq:online}
\end{equation}
where $\xi$ is an interaction trajectory, $r_t$ is the accumulated transition reward, and $\gamma$ discounts each inference-decision cycle. We use a regularized off-policy actor--critic procedure inspired by TD3~\citep{td3}, with twin critics and delayed actor updates. Critic targets combine multi-step returns from recorded interactions with bootstrapping on stored reference command windows. During autonomous rollouts, these references are the postprocessed base VLA commands. Bootstrapping uses the target critics without invoking a target actor or applying a new gate decision, while retaining committed commands in the critic state. These critic estimates provide a surrogate objective for improving the gated residual actor with action regularization. The actor loss applies the same fixed gate before critic evaluation. Gate-disabled samples contribute no gradient through the actor output while remaining available for critic learning. The runtime performs the updates; GPT-6 Astra supplies supervisory decisions.

\subsection{Asynchronous Execution with Training-Time RTC}
\label{sec:rtc}
VLA inference takes time, and a robot executing action chunks may otherwise pause while waiting for the next prediction. We use Training-Time Action Conditioning~\citep{trainingrtc} to prepare the VLA to continue an already committed action prefix. During offline training, consider a demonstration chunk $A=(A_0,\ldots,A_{H-1})$. We sample a prefix length $d<H$, a flow time $\tau\in[0,1]$, and noise $\epsilon$. The input keeps the prefix clean and interpolates the suffix between noise and demonstrated actions:
\begin{align}
 X_j^\tau &= A_j, && 0\leq j<d, \label{eq:prefix}\\
 X_j^\tau &= (1-\tau)A_j+\tau\epsilon_j, && d\leq j<H. \label{eq:suffix}
\end{align}
We use the data-to-noise flow-matching parameterization~\citep{flowmatching}, integrating from noise to data at inference. Along with the observation and instruction, the model receives a per-position time vector $\boldsymbol{\tau}$: its prefix entries equal 0 and its suffix entries equal $\tau$. The action loss averages squared error over valid suffix positions and action dimensions:
\begin{equation}
 \mathcal{L}_{\mathrm{action}}=\mathcal{L}_{\mathrm{RTC}}
 =\E\!\left[\operatorname{MSE}_{j\geq d,\,\mathrm{valid}}
 \left(v_{\theta,j}(X^\tau,o,\ell,\boldsymbol{\tau}),\epsilon_j-A_j\right)\right].
 \label{eq:rtc}
\end{equation}
Here, $v_{\theta,j}$ predicts the flow velocity at position $j$, and $\epsilon_j-A_j$ is its target under this convention. The sampled prefix represents actions whose execution is already committed; the nonempty suffix contains the continuation to generate. Training thus teaches the model to generate a continuation consistent with a given action segment.

During online interaction, the robot continues executing available commands while the VLA predicts the next chunk. The actor adjusts the modifiable continuation, and the runtime integrates it into execution. At the next inference cycle, the prefix is taken from the still-pending committed portion of the final issued commands, including any actor adjustments. Conditioning on this prefix keeps generation aligned with the commands that will actually be executed. Measured robot motion enters through the observation; it does not replace the committed command sequence.

The same execution mechanism is used for collecting online experience and running the updated policy. It coordinates action generation, online adjustment, and execution without changing the role of the trial-level supervisor. Training-time RTC handles continuity within an attempt; outcome assessment and restoration connect one attempt to the next. Together, these mechanisms support the RSI loop across both action-chunk and trial boundaries.

\section{Experiments}
\label{sec:experiments}
The evaluation consists of four studies. We first compare \method\ with DAgger~\citep{dagger}, HIL-SERL~\citep{hilserl}, Probe-Learn-Distill~\citep{probelearnDistill}, DSRL~\citep{diffusionsteering}, and RL Token~\citep{rltoken} under the HIL paradigm across five tasks on three robot platforms to validate the effectiveness of online policy learning. A second study evaluates GPT-based reward assignment, reset coordination, and exception handling to validate the feasibility of RSI under the AIL paradigm and explore its capability boundaries. We then examine task-progress predictions through representative trajectories and evaluate training-time RTC in a controlled ablation.

\subsection{Experimental Setup}
\label{sec:setup}
\begin{figure}[!htbp]
 \centering
 \includegraphics[width=\linewidth]{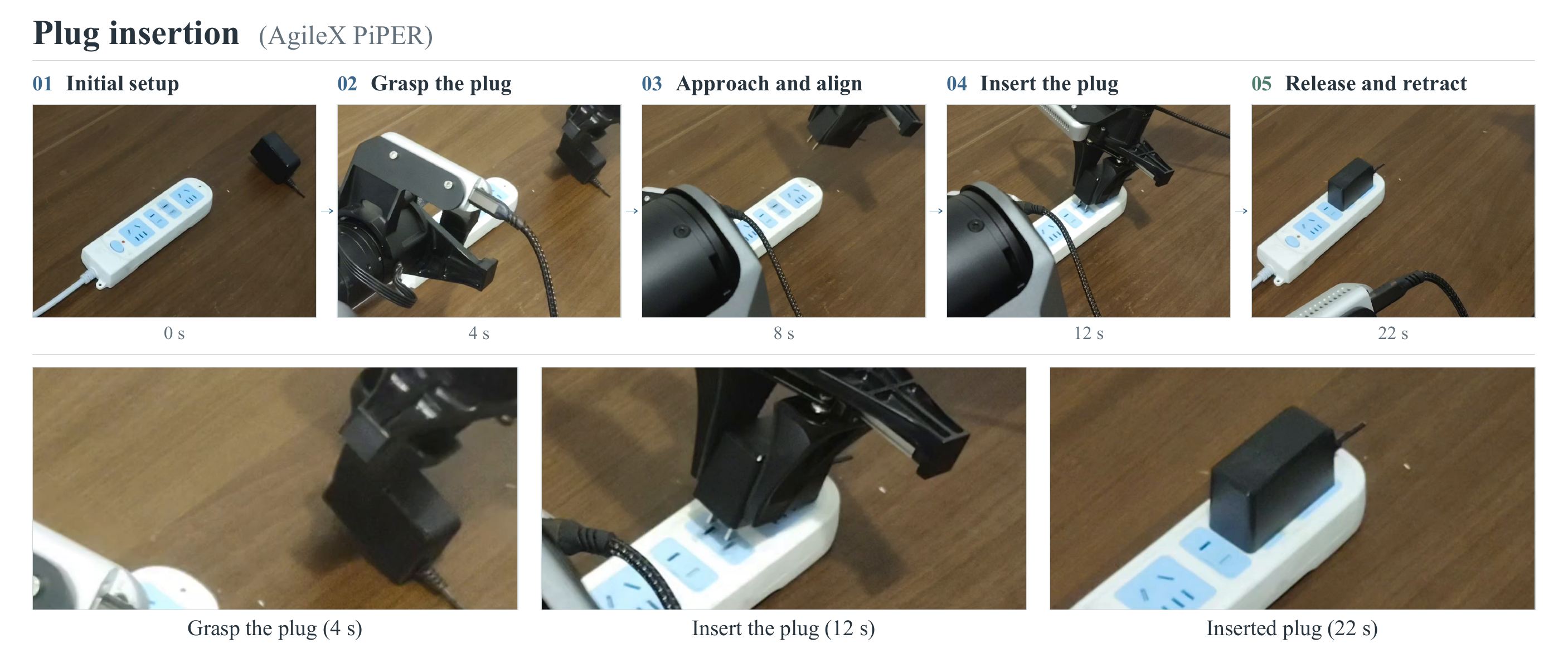}
 \caption{Representative execution of plug insertion on AgileX PiPER.}
 \label{fig:demo_plug}
\end{figure}

\begin{figure}[!htbp]
 \centering
 \includegraphics[width=\linewidth]{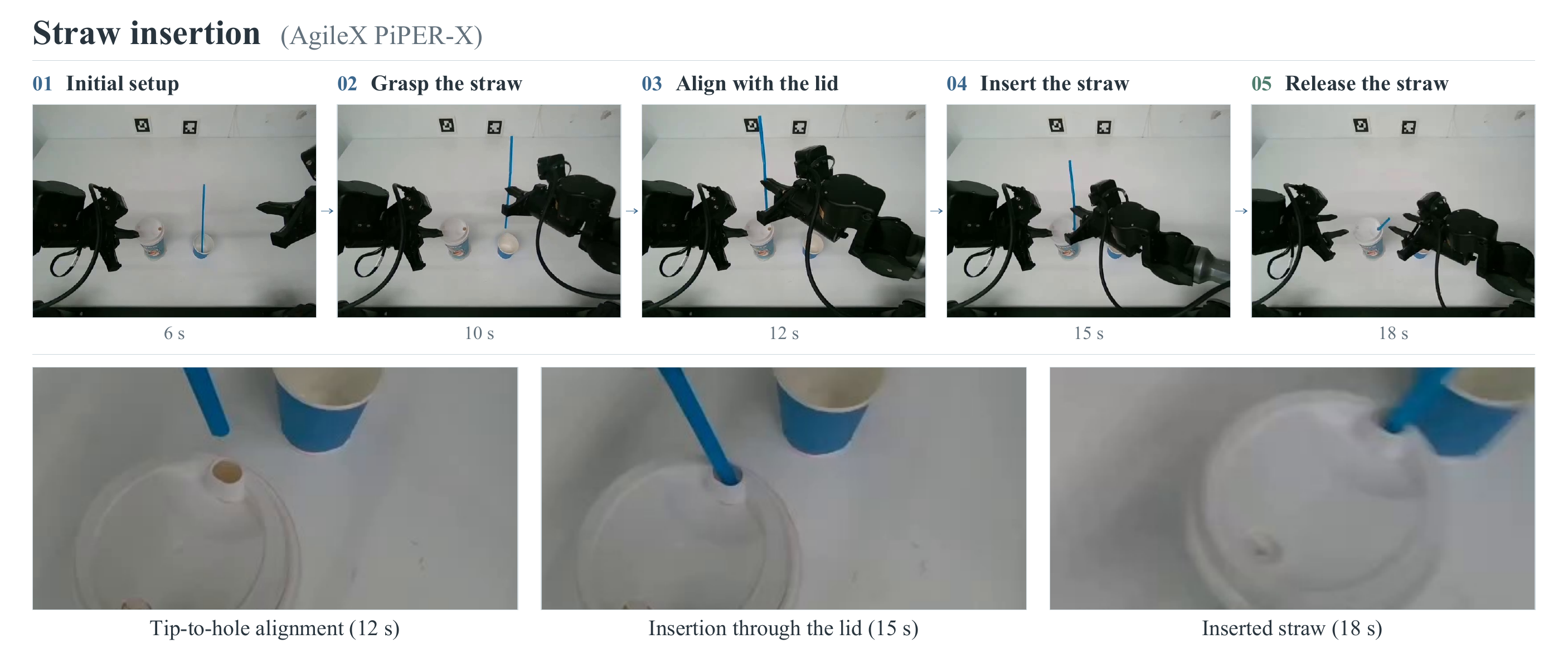}
 \caption{Representative execution of straw insertion on AgileX PiPER-X.}
 \label{fig:demo_straw}
\end{figure}

\begin{figure}[!htbp]
 \centering
 \includegraphics[width=\linewidth]{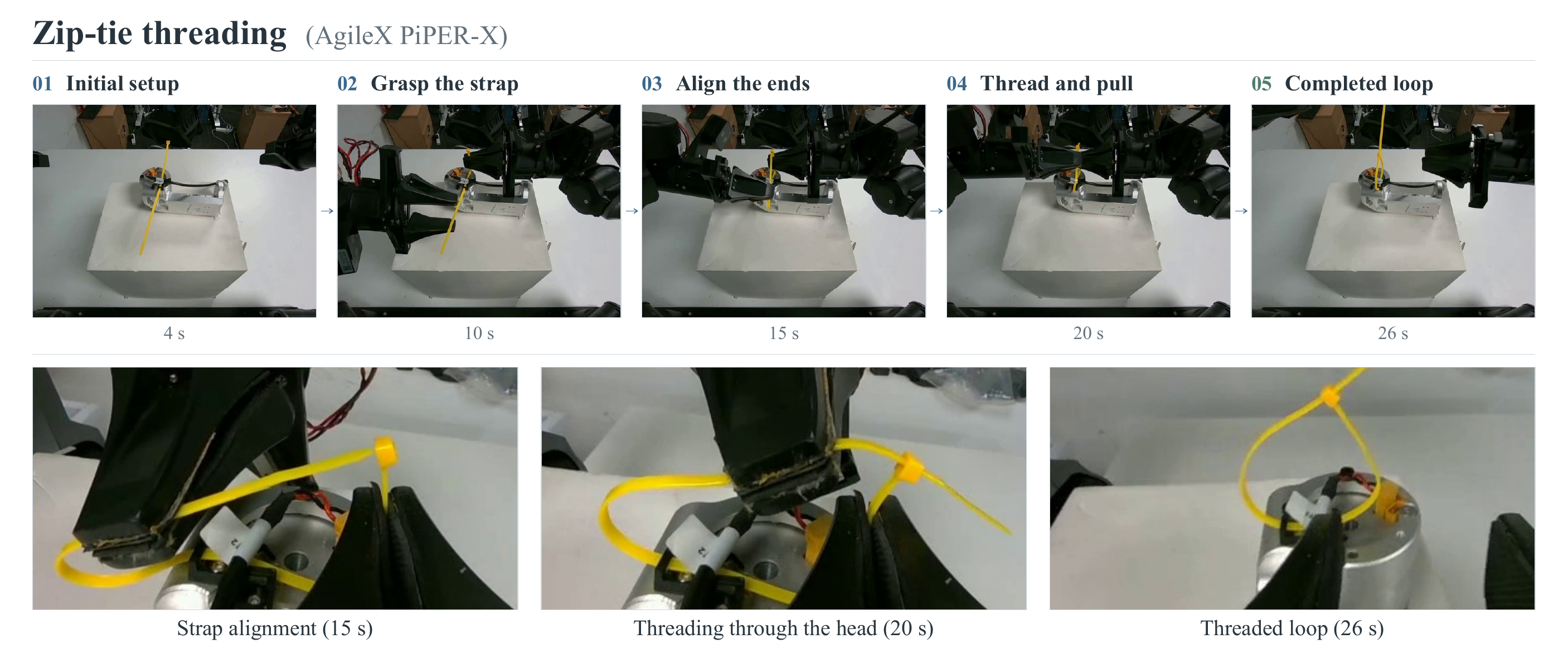}
 \caption{Representative execution of zip-tie threading on AgileX PiPER-X.}
 \label{fig:demo_zip_tie}
\end{figure}

\begin{figure}[!htbp]
 \centering
 \includegraphics[width=\linewidth]{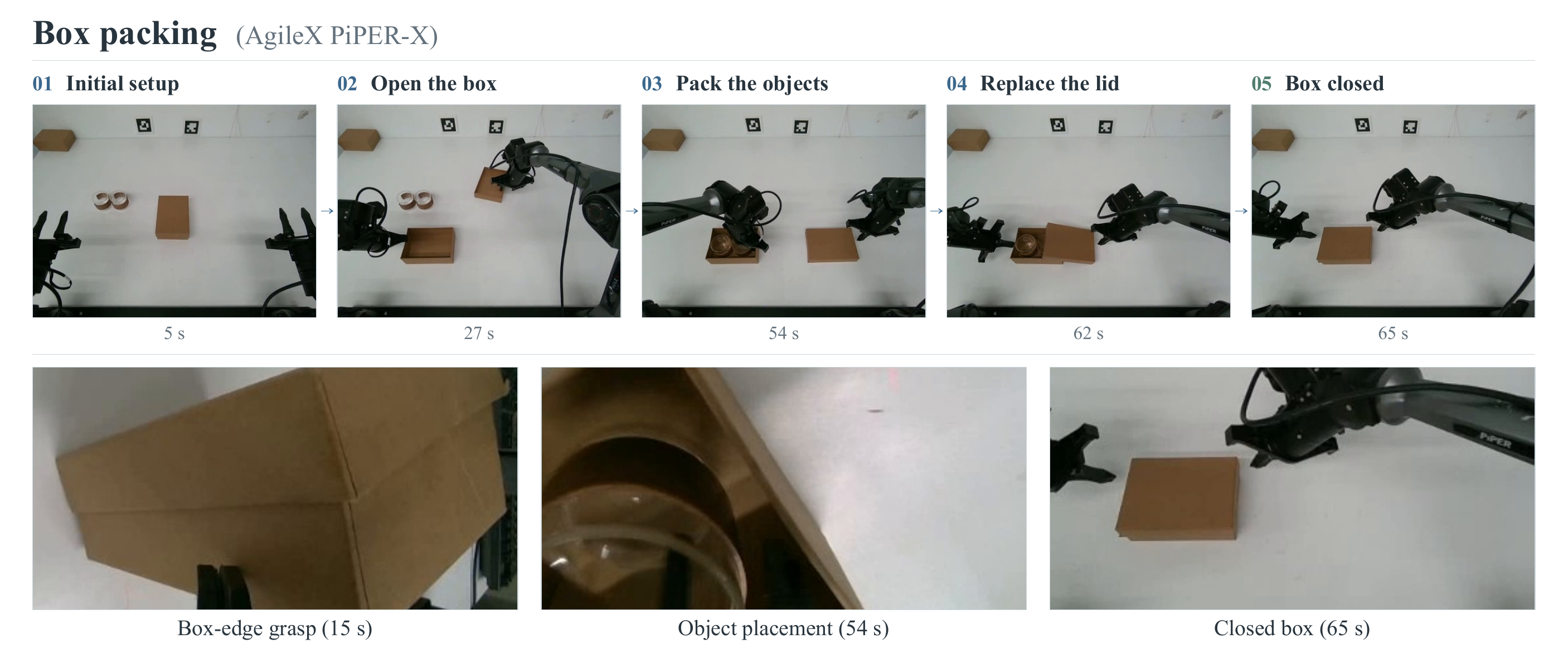}
 \caption{Representative execution of box packing on AgileX PiPER-X.}
 \label{fig:demo_box}
\end{figure}

\begin{figure}[!htbp]
 \centering
 \includegraphics[width=\linewidth]{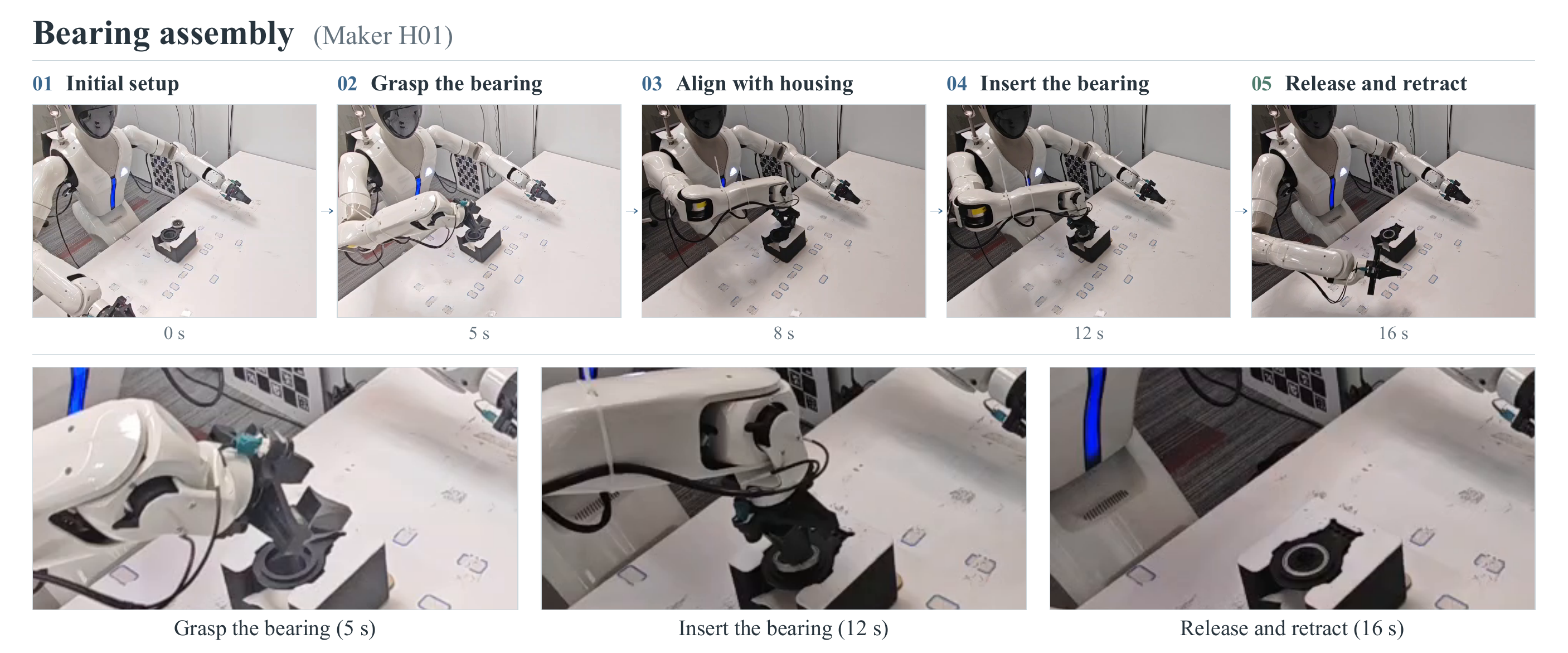}
 \caption{Representative execution of bearing assembly on Maker H01.}
 \label{fig:demo_bearing}
\end{figure}

We consider plug insertion on AgileX PiPER; box packing, straw insertion, and zip-tie threading on AgileX PiPER-X; and bearing assembly on Maker H01. These tasks cover contact-sensitive insertion, manipulation of slender or flexible objects, and multistage bimanual coordination. Success requires a seated plug after release, a closed box containing the target objects, a straw inserted through the lid, a zip tie threaded through its locking head, or a bearing seated in its housing, respectively. \Cref{fig:demo_box,fig:demo_zip_tie,fig:demo_straw,fig:demo_bearing,fig:demo_plug} show the task settings and representative executions, including key stages of the execution process for each task and details of precise insertion operations.

The method comparison uses common task definitions, camera observations, evaluation initial-state distributions, and online interaction budgets. Each baseline retains its prescribed learning procedure. Compatible methods share the pretrained initialization, while model configuration, expert supervision, and additional data-collection or distillation costs are specified for each implementation. Final policies are evaluated with learning disabled and the same task-specific time limits. Success is checked against the physical completion criteria independently of the reward predictor. We report successes divided by evaluation attempts for each task, together with the unweighted mean across the five tasks. The main comparison uses $N=10$ evaluation attempts per method and task. Each percentage is computed as $100k/N$ from an integer success count $k$. These evaluation counts are distinct from the training windows shown in the learning curves. For RSI, we further evaluate its capability boundaries through both quantitative and qualitative analyses.

\subsection{HIL Experiment: Comparison with Policy-Improvement Methods}
\label{sec:performance}
We compare against five representative approaches. DAgger aggregates expert labels for states visited by the learned policy~\citep{dagger}. HIL-SERL combines demonstrations and human corrections with sample-efficient online reinforcement learning~\citep{hilserl}. Probe-Learn-Distill learns residual specialist policies and distills their recovery trajectories into the base VLA~\citep{probelearnDistill}. DSRL improves a frozen diffusion or flow policy by learning its latent-noise distribution~\citep{diffusionsteering}. RL Token uses compact VLA features to train a lightweight actor--critic for online action refinement~\citep{rltoken}. \Cref{tab:main_comparison} reports final-policy success rates. \method\ achieves a success rate close to 100\% across all five tasks on all three robot platforms, while baseline performance varies across tasks involving contact precision, flexible-object handling, and multistage coordination.

RL Token achieves the highest mean success rate among the baselines at 90.0\%, matching \method\ on plug insertion and zip-tie threading. \method\ attains higher success rates on the remaining three tasks and improves the mean by 8.0 percentage points.

\begin{figure}[!ht]
 \centering
 \includegraphics[width=1.0\linewidth]{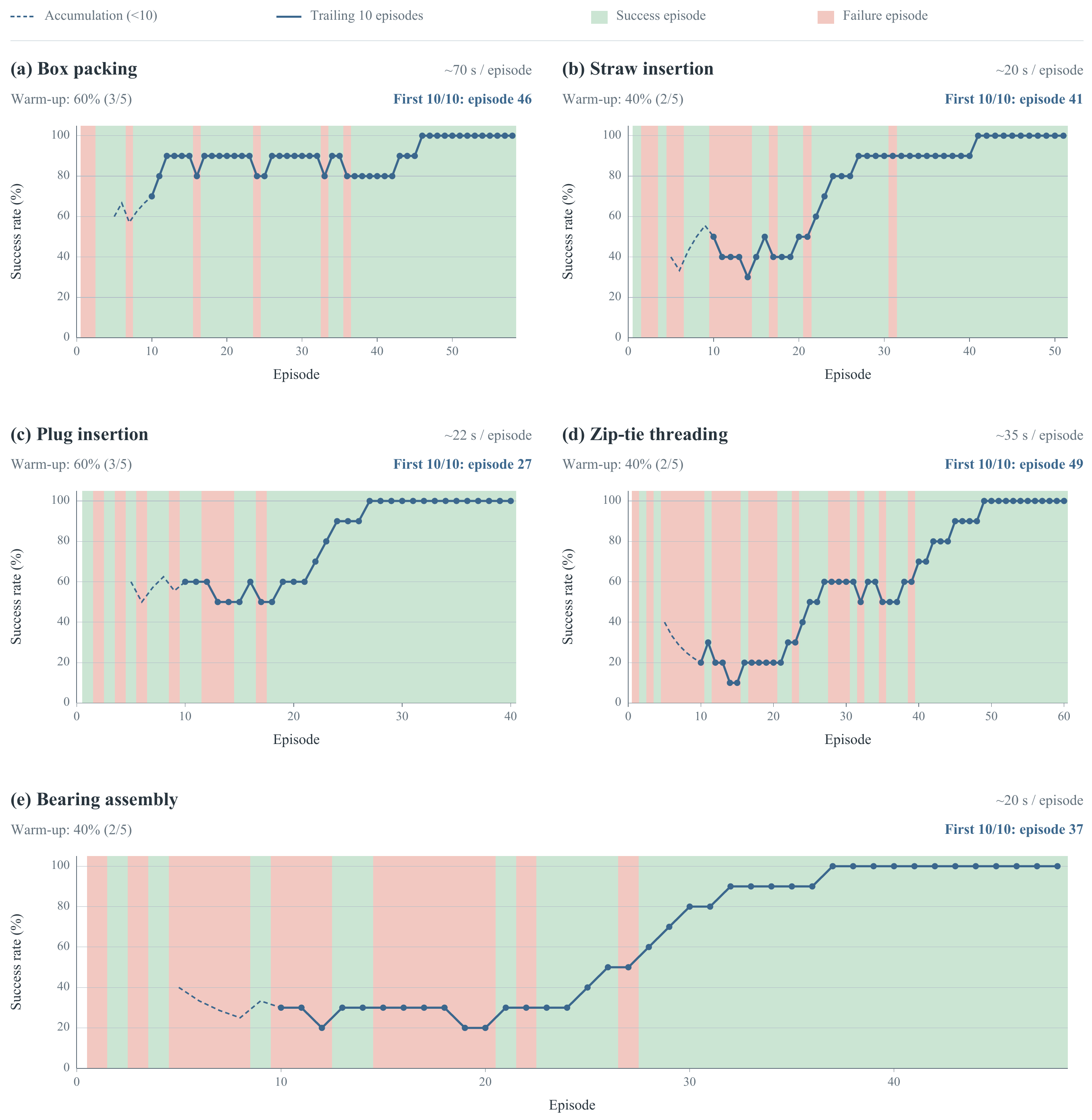}
 \caption{Training-time success during online improvement. Solid curves use a 10-episode window; dashed curves use cumulative success before a full window is available. Green and red backgrounds denote successful and unsuccessful attempts.}
 \label{fig:efficiency}
\end{figure}

In addition to final performance, \cref{fig:efficiency} shows the learning trajectories of \method. The dashed segments display cumulative success from the first recorded episode, starting at episode 5; the solid segments use the trailing 10 recorded episodes. The recorded runs first reach 10/10 at episodes 27, 37, 41, 46, and 49 for plug insertion, bearing assembly, straw insertion, box packing, and zip-tie threading, respectively. These curves characterize training-time behavior; \Cref{tab:main_comparison} reports separate final-policy evaluations. The annotated seconds per episode describe approximate execution pace rather than full HIL cycle time.

\FloatBarrier
\clearpage

\begin{table}[!t]
 \centering\small
 \setlength{\tabcolsep}{4pt}
 \renewcommand{\arraystretch}{1.4}
 \begin{tabularx}{\linewidth}{l *{6}{C}}
  \toprule
  Robot & AgileX PiPER & \multicolumn{3}{c}{AgileX PiPER-X} & Maker H01 & \\
  \cmidrule(lr){2-2}\cmidrule(lr){3-5}\cmidrule(lr){6-6}
  Method & \makecell{Plug\\insertion} & \makecell{Box\\packing} & \makecell{Zip-tie\\threading} & \makecell{Straw\\insertion} & \makecell{Bearing\\assembly} & Mean \\
  \midrule
  DAgger & 90 & 80 & 60 & 90 & 80 & 80.0 \\
  HIL-SERL & 20 & 10 & 10 & 20 & 10 & 14.0 \\
  Probe-Learn-Distill & 50 & 40 & 30 & 40 & 30 & 38.0 \\
  DSRL & 90 & 80 & 80 & 90 & 90 & 86.0 \\
  RL Token & 100 & 90 & 90 & 90 & 80 & 90.0 \\
  \textbf{\method\ (ours)} & 100 & 100 & 90 & 100 & 100 & 98.0 \\
  \bottomrule
 \end{tabularx}
 \caption{Final-policy comparison. Entries report success rate (\%); Mean is the unweighted task average.}
 \label{tab:main_comparison}
\end{table}

\FloatBarrier

\subsection{AIL Experiment: GPT-Based Supervision for RSI}
\label{sec:rsi_loop}

This study evaluates three supervisory functions: reward assessment, reset coordination, and exception handling, using GPT-6 Astra~\citep{gpt6astra} with fixed parameters, prompts, and tool access. Outcome labels are checked against independently annotated attempts. Reset tests start from completed-task and failed-attempt states. Exception tests contain labeled abnormal events and matched normal-operation sequences. Evaluation units are an assessed attempt, a reset request, and an exception event or normal sequence.

\begin{figure}[!htbp]
 \centering
 \IfFileExists{images/04_RSI_close_loop_3.pdf}{%
  \includegraphics[width=\linewidth]{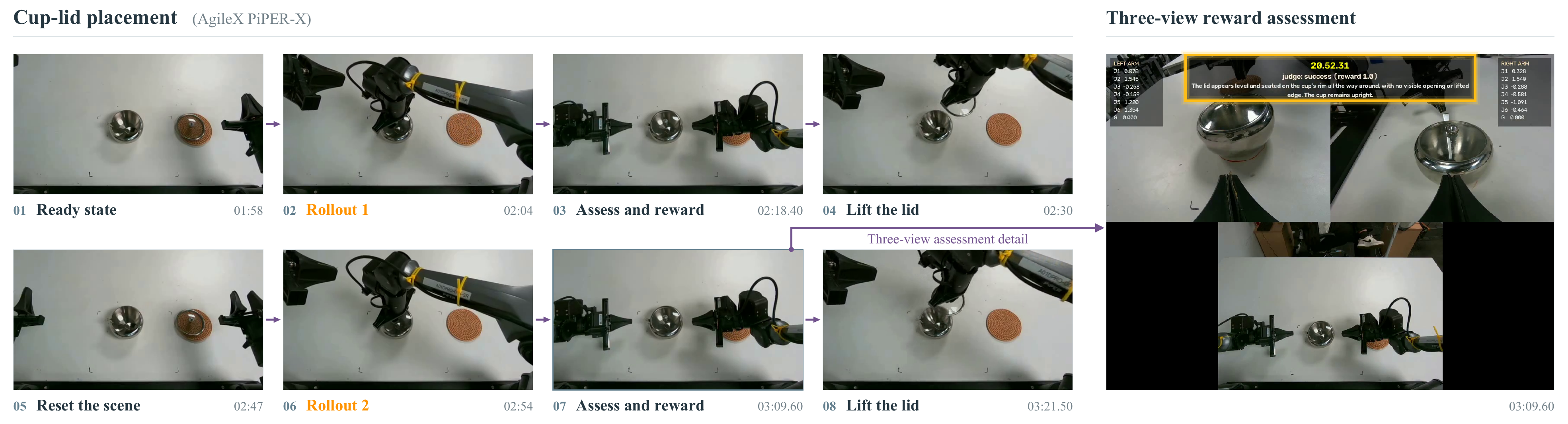}%
 }{%
  \includegraphics[width=\linewidth]{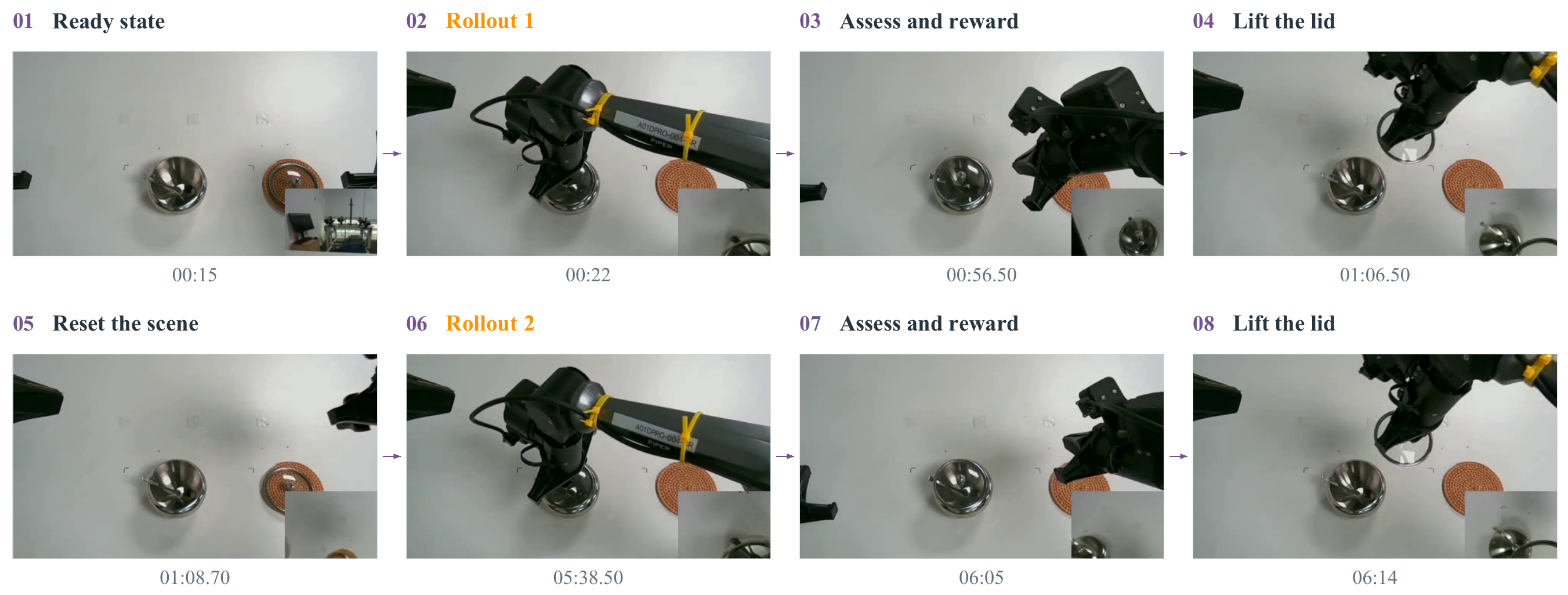}%
 }
 \caption{RSI on cup-lid placement: Successive cup-lid-placement rollouts connected by task execution, outcome assessment and reward assignment, lid removal and scene restoration, and a subsequent rollout.}
 \label{fig:rsi_loop_cup_lid}
\end{figure}

We first establish the complete AIL-based RSI workflow through a cup-lid placement task, connecting RL policy execution for placing the lid on the cup (forward process) with AIL-based outcome assessment and reward assignment, lid removal and return to the coaster (reverse process), and exception handling. This validates the feasibility of implementing RSI through AIL. A representative sequence is shown in \cref{fig:rsi_loop_cup_lid}.

\begin{figure}[!ht]
 \centering
 \includegraphics[width=\linewidth]{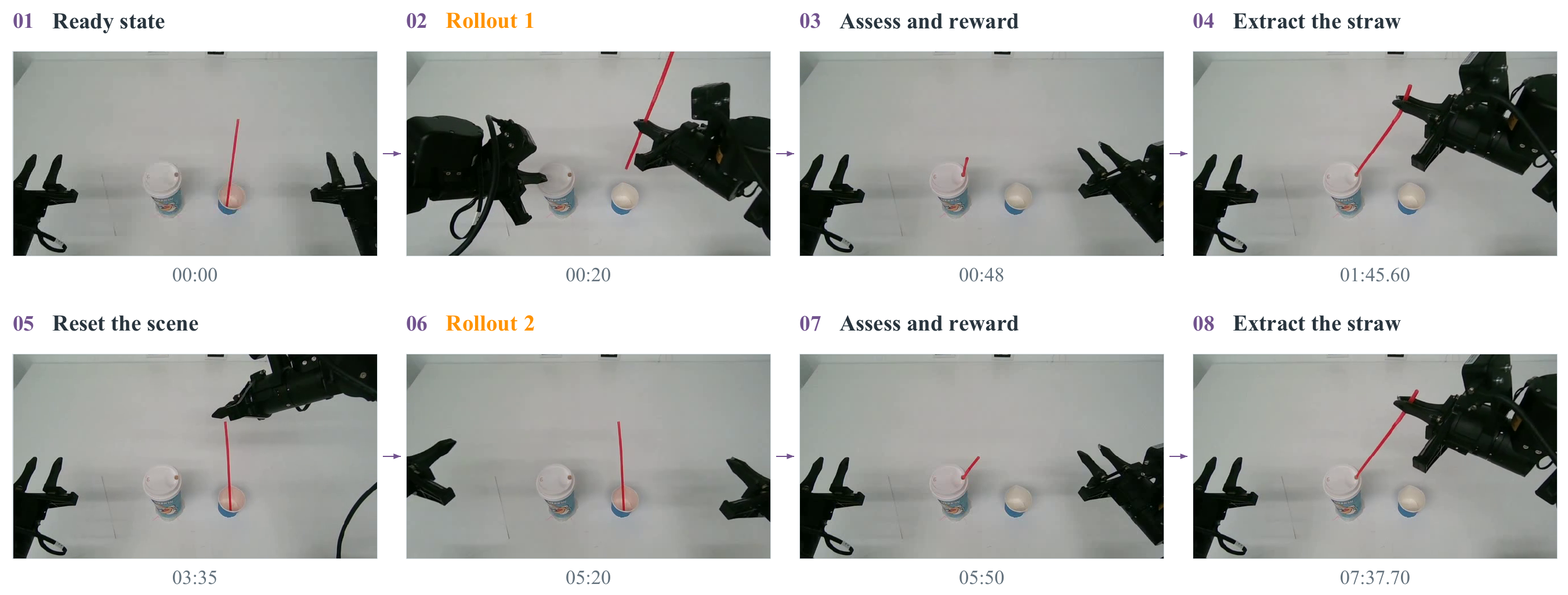}
 \caption{RSI on straw insertion: Successive straw-insertion rollouts connected by outcome assessment and reward assignment, straw extraction and scene restoration, and a subsequent rollout.}
 \label{fig:rsi_loop}
\end{figure}

\begin{figure}[!ht]
 \centering
 \includegraphics[width=\linewidth]{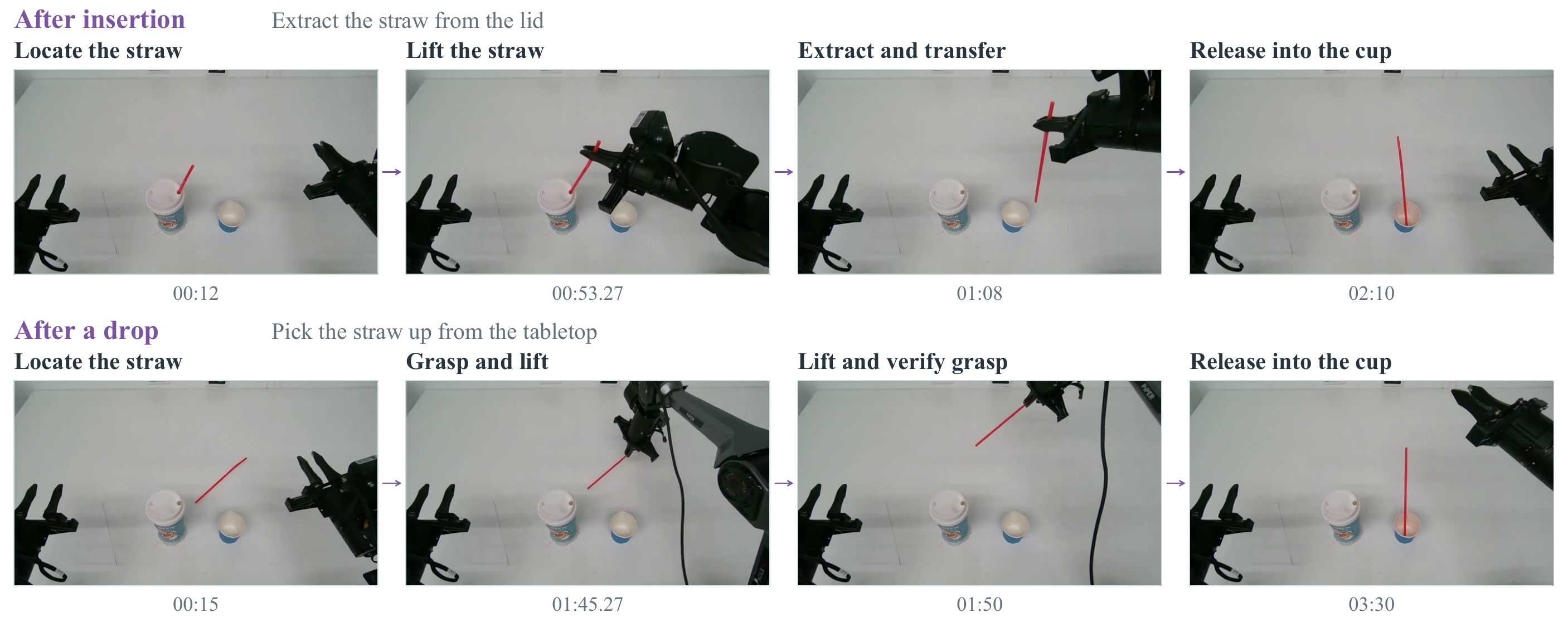}
 \caption{Scene-dependent reset routines for an inserted straw and a dropped straw. Both aim to restore the object configuration required by the next attempt.}
 \label{fig:reset}
\end{figure}

\begin{figure}[H]
 \centering
 \includegraphics[width=\linewidth]{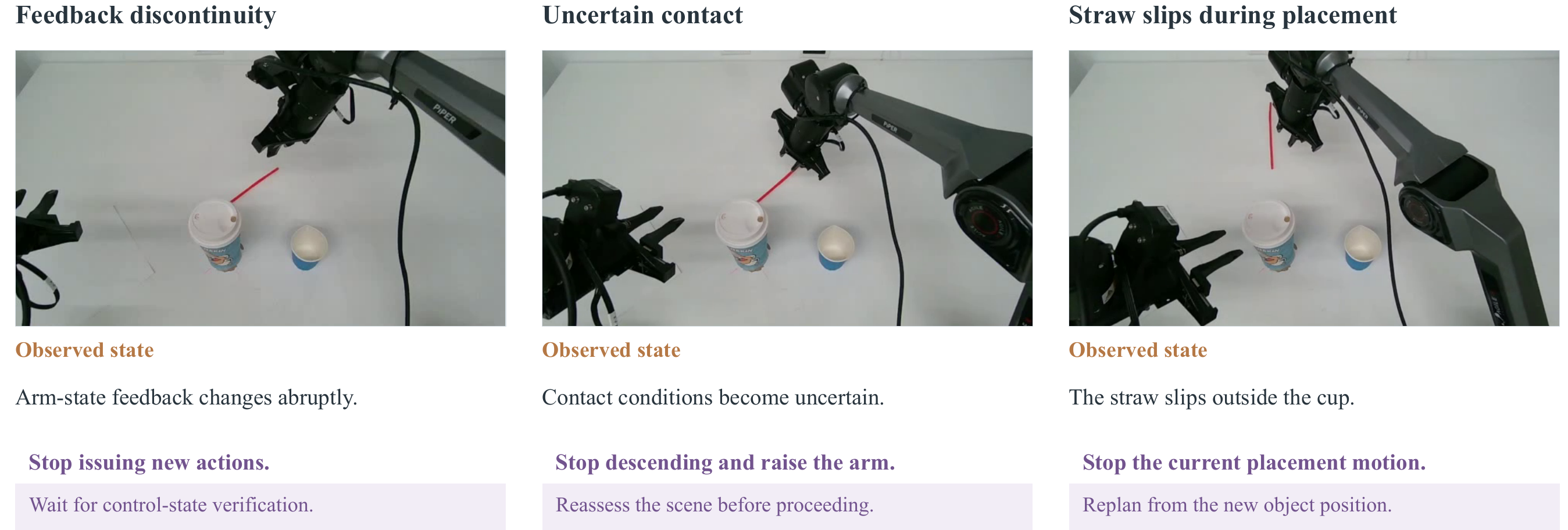}
 \caption{Exception-handling examples: feedback discontinuity, uncertain contact, and object slip.}
 \label{fig:exceptions}
\end{figure}

We then evaluate AIL across all tasks and verify that the complete RSI workflow can be executed for every task, demonstrating the effectiveness of the proposed GigaBrain-R0 framework. However, compared with HIL, AIL still suffers from longer execution times and limitations in handling certain exceptional situations. \Cref{tab:gpt_supervision} reports the reward-assignment and reset-coordination metrics. Finally, we present a detailed qualitative analysis of the complete RSI process, with particular emphasis on exception handling, using straw insertion as an example, as shown in \cref{fig:rsi_loop,fig:reset,fig:exceptions}.

\paragraph{Reward assignment.}
We measure agreement with the task-specific reward label using accuracy over all assessment requests, counting invalid outputs and timeouts as incorrect predictions. The false-success rate is the fraction of truly incomplete attempts that are incorrectly labeled successful. This metric exposes reward errors that can reinforce unsuccessful behavior even when overall accuracy is high. Decision latency is measured from the availability of the assessment input to a valid returned label, including communication and retries; we report its 95th percentile over requests with valid returns, alongside the all-request accuracy. Fine-grained completion categories follow each task's labeling scheme rather than an assumed universal numerical reward scale.

\paragraph{Reset coordination.}
A reset succeeds when both the object arrangement and robot configuration satisfy the next rollout's starting conditions. We report first-pass success, success within a fixed retry and time budget, mean retries per request, and mean request duration. Both success rates use all reset requests as the denominator. Duration is measured from the reset request to either a verified ready state or termination at failure or timeout, so unsuccessful requests remain in the timing statistics. The retry and time limits are held fixed within each task.

\paragraph{Exception handling.}

Real-world manipulation inevitably deviates from the nominal plan, so the system monitors execution and handles anomalies in two stages: it halts ongoing behavior to avoid unsafe outcomes, then applies a failure-specific recovery. We consider three exception types. Feedback discontinuity, mainly caused by latency or abnormal GPT-6 Astra outputs, is resolved only by waiting or retrying. Uncertain contact, stemming from ambiguous observations, is typically resolved through repeated autonomous attempts. Object slip changes the scene state and requires replanning from the object’s new position. Demonstration data covering exception handling substantially improves recovery.

\begin{table}[!ht]
 \centering\small
 \setlength{\tabcolsep}{4pt}
 \renewcommand{\arraystretch}{1.5}
 \textbf{(a) Reward assignment}\par\smallskip
 \begin{tabularx}{\linewidth}{Y *{3}{C}}
  \toprule
  Task & \makecell{Accuracy\\(\%) $\uparrow$} & \makecell{False success\\(\%) $\downarrow$} & \makecell{Decision p95\\(s) $\downarrow$} \\
  \midrule
  Cup-lid placement & 99.50 & 0.25 & 12 \\
  Straw insertion & 100.00 & 0.00 & 14 \\
  Zip-tie threading & 100.00 & 0.00 & 15 \\
  Plug insertion & 99.75 & 0.00 & 12 \\
  Box packing & 99.25 & 0.50 & 16 \\
  Bearing assembly & 97.75 & 2.50 & 13 \\
  \bottomrule
 \end{tabularx}
 \par\medskip\textbf{(b) Reset coordination}\par\smallskip
 \begin{tabularx}{\linewidth}{Y *{4}{C}}
  \toprule
  Task & \makecell{First-pass\\success (\%) $\uparrow$} & \makecell{Budgeted\\success (\%) $\uparrow$} & \makecell{Mean\\retries $\downarrow$} & \makecell{Mean duration\\(s) $\downarrow$} \\
  \midrule
  Cup-lid placement & 90 & 95 & 0.20 & 255 \\
  Straw insertion & 85 & 95 & 0.25 & 246 \\
  Zip-tie threading & 80 & 90 & 0.35 & 247 \\
  Plug insertion & 90 & 95 & 0.15 & 225 \\
  Box packing & 85 & 95 & 0.25 & 429 \\
  Bearing assembly & 90 & 95 & 0.15 & 289 \\
  \bottomrule
 \end{tabularx}
 \caption{GPT-based supervision. Reward and reset metrics follow the definitions in the text. Arrows indicate the preferred direction.}
 \label{tab:gpt_supervision}
\end{table}



The recordings in \cref{fig:rsi_loop_cup_lid,fig:rsi_loop,fig:reset,fig:exceptions} illustrate the behaviors measured by this study. As shown in \cref{fig:rsi_loop_cup_lid}, we first validate RSI using a cup-lid placement task. The results demonstrate that RSI can be successfully implemented through AIL, particularly by automatically providing reward feedback to indicate whether a task has been successfully completed. We then extend the experiments to additional tasks. \Cref{fig:rsi_loop,fig:reset,fig:exceptions} show that scene-dependent straw resets select different actions for extracting an inserted straw and retrieving one from the tabletop. The exception cases show stopping, reassessing, and requesting recovery when arm-state feedback changes, contact becomes uncertain, or an object slips. Our framework leverages GPT-6 Astra to close the operational loop and autonomously handle diverse situations.

As shown in \Cref{tab:gpt_supervision}, although GPT-6 Astra achieves high reward-assignment accuracy and reset success rates, it remains slow to respond and struggles with certain exceptional situations, preventing seamless, human-like assistance. A single reward assessment takes over 10 seconds, while a single reset operation takes over 200 seconds. Moreover, some situations require substantially longer attempts to resolve or cannot be handled at all. These limitations reflect the current capabilities of GPT-6 Astra, and we anticipate that future versions or more capable agent alternatives will address these challenges.

\FloatBarrier

\subsection{Task Progress Analysis}
\label{sec:progress_analysis}
\begin{figure}[!htbp]
 \centering
 \includegraphics[width=\linewidth]{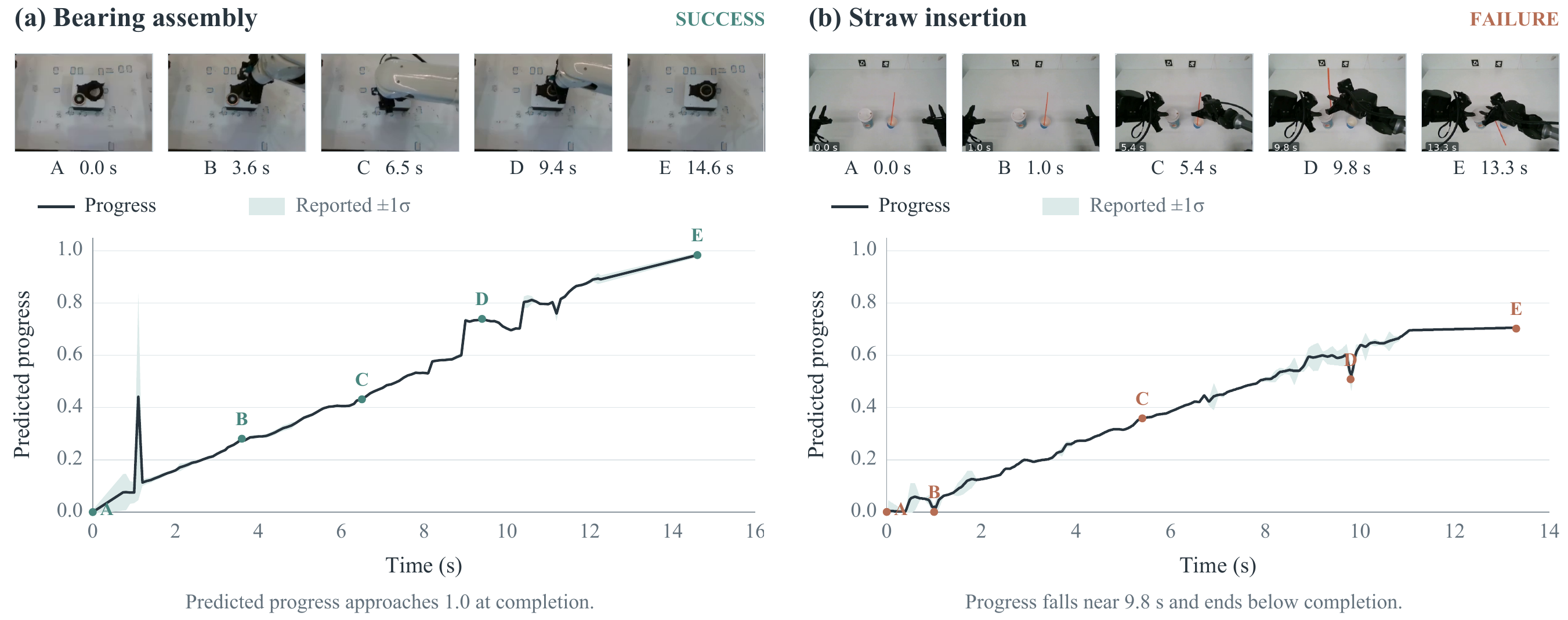}
 \caption{Predicted task progress aligned with representative frames from successful bearing assembly and failed straw insertion. Curves show the mean of the predicted progress distribution; shading denotes $\pm 1$ standard deviation.}
 \label{fig:progress}
\end{figure}

\Cref{fig:progress} qualitatively examines predicted task progress alongside representative execution frames. In the successful bearing-assembly attempt, the estimate generally rises toward completion despite transient fluctuations early in the trajectory. In the unsuccessful straw-insertion attempt, it decreases near 9.8\,s. Note that success-only supervision favors recognizing familiar setbacks over unseen failures; progress may rise despite failure, remaining below 1.0 here. The same progress branch supplies task features for online learning.

\subsection{Ablation: Training-time RTC}
\label{sec:rtc_ablation}
We compare synchronous execution with the complete training-time RTC configuration. Both variants use the same pretrained initialization, task data, offline optimization budget, actor--critic architecture, progress features, and HIL supervisor. Online interaction and update budgets are also matched. The synchronous variant trains without action-prefix conditioning and waits for the next chunk after the current one finishes. The RTC variant uses prefix-conditioned training and overlaps action generation with execution. This comparison evaluates the combined training and execution configuration of RTC.

\Cref{tab:rtc_ablation} reports task success rates. Training-time RTC achieves a success rate close to 100\% across all tasks and robot platforms, compared with an 80\% mean for synchronous execution.

\begin{table}[!htbp]
 \centering\small
 \setlength{\tabcolsep}{4pt}
 \renewcommand{\arraystretch}{1.0}
 \begin{tabularx}{\linewidth}{Y l C}
  \toprule
  Task & Execution & \makecell{Success (\%) $\uparrow$} \\
  \midrule
  \multirow{2}{*}{Plug insertion} & Synchronous & 90 \\
   & Training-time RTC & 100 \\
  \addlinespace
  \multirow{2}{*}{Box packing} & Synchronous & 75 \\
   & Training-time RTC & 100 \\
  \addlinespace
  \multirow{2}{*}{Zip-tie threading} & Synchronous & 65 \\
   & Training-time RTC & 90 \\
  \addlinespace
  \multirow{2}{*}{Bearing assembly} & Synchronous & 85 \\
   & Training-time RTC & 100 \\
  \addlinespace
  \multirow{2}{*}{Straw insertion} & Synchronous & 85 \\
   & Training-time RTC & 100 \\
  \bottomrule
 \end{tabularx}
 \caption{RTC comparison. Entries report success rate (\%).}
 \label{tab:rtc_ablation}
\end{table}

\Needspace{4\baselineskip}
\section{Conclusion}
We presented \method, a flexible and effective online reinforcement learning framework for precise robotic manipulation that supports both Human-in-the-Loop (HIL) and Agent-in-the-Loop (AIL), with AIL enabling Recursive Self-Improvement (RSI). The framework connects real-world manipulation, outcome assessment, scene restoration, and online policy updates. A fixed supervisory model helps turn completed or interrupted attempts into new opportunities for practice. A lightweight actor--critic improves the robot's actions while retaining a frozen VLA prior. Task-progress supervision supplies reusable features and progress estimates, and training-time RTC aligns action generation with the commands already committed for execution.

Across five manipulation tasks on three robot platforms, the reported online runs reach 10 consecutive successful attempts, and the final demonstrations across at least 10 consecutive trials per task achieve a success rate close to 100\%. RSI case studies demonstrate successive rollouts, scene-dependent resets, and recovery decisions under unexpected conditions. Together, these results show how policy adaptation and the physical organization of practice can operate within one system. Further work will quantify component-level gains, end-to-end learning cost, reliability across repeated runs and broader deployment conditions, and upgrades to the agentic system.

\bibliographystyle{plainnat}
\bibliography{main}
\end{document}